\documentclass[runningheads,orivec]{llncs}

\usepackage[T1]{fontenc}
\usepackage{newtxtext}
\usepackage[varvw]{newtxmath}
\usepackage{graphicx}
\usepackage{booktabs}
\usepackage{multirow}
\usepackage{makecell}
\usepackage[table]{xcolor}
\usepackage[hypertexnames=false,hyperfootnotes=false,colorlinks=true,linkcolor=blue,citecolor=blue,urlcolor=blue]{hyperref}
\hypersetup{
  pdftitle={A Unified Framework for Automated Report Generation from Multi-Sequence Fetal Brain MRI},
  pdfauthor={Xuguang Bai, Hongjia Yang, Zhonghan Wang, Yijin Li, Yi Liao, Yifei Chen, Zihan Li, Haibo Qu, Mingxuan Liu, Qiyuan Tian}
}

\definecolor{rkFirst}{HTML}{8B1E1E}
\definecolor{rkSecond}{HTML}{173F7A}
\definecolor{rkThird}{HTML}{101010}
\definecolor{panelTag}{HTML}{BF170D}
\definecolor{oursRowBg}{HTML}{E3F5F1}
\providecommand{\mstack}[2]{%
  \begin{tabular}[c]{@{}c@{}}\rule{0pt}{1.82ex}#1\\[-2.0pt]{\scriptsize #2}\rule[-0.48ex]{0pt}{0pt}\end{tabular}%
}
\providecommand{\rkone}[2]{\mstack{\textcolor{rkFirst}{\textbf{#1}}}{\textcolor{rkFirst}{#2}}}
\providecommand{\rktwo}[2]{\mstack{\textcolor{rkSecond}{\textbf{#1}}}{\textcolor{rkSecond}{#2}}}
\providecommand{\rkthree}[2]{\mstack{\textcolor{rkThird}{\textbf{#1}}}{\textcolor{rkThird}{#2}}}
\providecommand{\rknorm}[2]{\mstack{#1}{\textcolor{black!72}{#2}}}

\newcommand{\tabReportSota}{%
\begin{table}[!t]
\caption{\textbf{Multi-cohort report generation and ablation results.} \textbf{a}--\textbf{c}, FetalRep vs.\ six 3D baselines in within-scanner (\textbf{a}, $n = 915$), cross-scanner (\textbf{b}, $n = 4{,}413$), and external (\textbf{c}, $n = 318$) validation. \textbf{d}, Progressive ablation on the within-scanner validation cohort ($n = 915$). Cells show point estimates and 95\% bootstrap CIs. Holm-adjusted $P$~values compare FetalRep (shaded) with each panel's CRG-final runner-up. \textcolor{rkFirst}{\textbf{Bold red}}, \textcolor{rkSecond}{\textbf{bold blue}}, and \textbf{bold black} mark the top three results.}
\label{tab:fetalrep_sota}
\centering
\begingroup
\setlength{\tabcolsep}{2.8pt}
\setlength{\aboverulesep}{0pt}
\setlength{\belowrulesep}{0pt}
\renewcommand{\arraystretch}{0.82}
\resizebox{\textwidth}{!}{%
\begin{tabular}{@{}l c ccc ccc cc c@{}}
\toprule
\multirow{3.1}{*}{\textbf{Method}} &
\rule[-0.8ex]{0pt}{2.6ex}\textbf{Primary} &
\multicolumn{3}{c}{\textbf{Abnormality reporting}} &
\multicolumn{3}{c}{\textbf{Obstetric attributes}} &
\multicolumn{2}{c}{\textbf{Text similarity}} &
\multirow{3.1}{*}{\textbf{$P$~value}} \\
\cmidrule(lr){2-2}\cmidrule(lr){3-5}\cmidrule(lr){6-8}\cmidrule(lr){9-10}
 &
\rule[-1.0ex]{0pt}{3.0ex}\textbf{CRG-final}\,$\uparrow$ &
\textbf{Macro-F1}\,$\uparrow$ &
\textbf{\begin{tabular}[c]{@{}c@{}}Macro\\[-1.5pt]recall\end{tabular}}\,$\uparrow$ &
\textbf{\begin{tabular}[c]{@{}c@{}}Macro\\[-1.5pt]prec.\end{tabular}}\,$\uparrow$ &
\textbf{\begin{tabular}[c]{@{}c@{}}Position\\[-1.5pt]macro-F1\end{tabular}}\,$\uparrow$ &
\textbf{\begin{tabular}[c]{@{}c@{}}Placenta\\[-1.5pt]macro-F1\end{tabular}}\,$\uparrow$ &
\textbf{\begin{tabular}[c]{@{}c@{}}GA MAE\\[-1.5pt](days)\end{tabular}}\,$\downarrow$ &
\textbf{BLEU-4}\,$\uparrow$ &
\textbf{ROUGE-L}\,$\uparrow$ & \\
\midrule
\multicolumn{11}{@{}l}{\rule[-0.75ex]{0pt}{2.65ex}\textbf{\textcolor{panelTag}{\textit{a}}\enspace \textit{Within-scanner validation ($n = 915$)}}} \\
\midrule
\,Med3DVLM & \rknorm{0.366}{[0.361--0.372]} & \rknorm{0.046}{[0.033--0.062]} & \rknorm{0.035}{[0.026--0.046]} & \rkthree{0.121}{[0.046--0.201]} & \rknorm{0.434}{[0.410--0.458]} & \rkthree{0.230}{[0.216--0.246]} & \rknorm{27.177}{[25.837--28.665]} & \rknorm{0.386}{[0.362--0.410]} & \rknorm{0.561}{[0.547--0.576]} &  \\
\,RadFM & \rknorm{0.370}{[0.365--0.375]} & \rknorm{0.031}{[0.023--0.039]} & \rknorm{0.026}{[0.018--0.035]} & \rknorm{0.055}{[0.042--0.068]} & \rkthree{0.526}{[0.500--0.551]} & \rknorm{0.173}{[0.160--0.186]} & \rknorm{13.421}{[12.738--14.090]} & \rkthree{0.667}{[0.656--0.678]} & \rkthree{0.782}{[0.776--0.787]} &  \\
\,CT2Rep & \rknorm{0.380}{[0.374--0.386]} & \rknorm{0.051}{[0.040--0.065]} & \rknorm{0.047}{[0.038--0.056]} & \rknorm{0.114}{[0.053--0.189]} & \rknorm{0.494}{[0.467--0.519]} & \rknorm{0.220}{[0.202--0.238]} & \rknorm{20.353}{[19.289--21.367]} & \rknorm{0.643}{[0.631--0.653]} & \rknorm{0.778}{[0.772--0.783]} &  \\
\,M3D-LaMed & \rknorm{0.380}{[0.374--0.385]} & \rknorm{0.052}{[0.042--0.062]} & \rknorm{0.043}{[0.036--0.052]} & \rknorm{0.113}{[0.052--0.172]} & \rknorm{0.502}{[0.475--0.528]} & \rknorm{0.200}{[0.186--0.214]} & \rktwo{10.966}{[10.328--11.625]} & \rktwo{0.672}{[0.660--0.683]} & \rktwo{0.786}{[0.780--0.792]} &  \\
\,PIRTA & \rkthree{0.391}{[0.385--0.397]} & \rkthree{0.078}{[0.057--0.108]} & \rkthree{0.065}{[0.052--0.084]} & \rktwo{0.297}{[0.066--0.340]} & \rknorm{0.501}{[0.475--0.525]} & \rknorm{0.225}{[0.210--0.239]} & \rknorm{14.844}{[14.120--15.591]} & \rknorm{0.655}{[0.644--0.666]} & \rknorm{0.775}{[0.769--0.781]} &  \\
\,DEAR & \rktwo{0.405}{[0.398--0.413]} & \rktwo{0.085}{[0.069--0.102]} & \rktwo{0.080}{[0.066--0.095]} & \rknorm{0.102}{[0.077--0.134]} & \rktwo{0.546}{[0.504--0.598]} & \rktwo{0.320}{[0.293--0.348]} & \rkthree{12.243}{[11.621--12.922]} & \rknorm{0.664}{[0.654--0.674]} & \rknorm{0.770}{[0.764--0.776]} &  \\
\rowcolor{oursRowBg}\textbf{\,FetalRep} & \rkone{0.509}{[0.498--0.521]} & \rkone{0.281}{[0.239--0.319]} & \rkone{0.273}{[0.235--0.311]} & \rkone{0.357}{[0.269--0.440]} & \rkone{0.662}{[0.604--0.724]} & \rkone{0.572}{[0.533--0.606]} & \rkone{5.404}{[5.099--5.733]} & \rkone{0.706}{[0.697--0.715]} & \rkone{0.795}{[0.788--0.801]} & \cellcolor{white}\multirow{-12.6}{*}{${<}0.001$\;} \\
\midrule
\multicolumn{11}{@{}l}{\rule[-0.75ex]{0pt}{2.65ex}\textbf{\textcolor{panelTag}{\textit{b}}\enspace \textit{Cross-scanner validation ($n = 4{,}413$)}}} \\
\midrule
\,Med3DVLM & \rknorm{0.368}{[0.365--0.370]} & \rknorm{0.045}{[0.038--0.052]} & \rknorm{0.040}{[0.034--0.047]} & \rknorm{0.074}{[0.050--0.114]} & \rknorm{0.430}{[0.417--0.445]} & \rkthree{0.248}{[0.238--0.257]} & \rknorm{28.674}{[27.947--29.473]} & \rknorm{0.287}{[0.277--0.296]} & \rknorm{0.465}{[0.457--0.472]} &  \\
\,RadFM & \rknorm{0.376}{[0.374--0.379]} & \rknorm{0.037}{[0.033--0.040]} & \rknorm{0.050}{[0.044--0.055]} & \rknorm{0.037}{[0.031--0.046]} & \rktwo{0.474}{[0.462--0.486]} & \rknorm{0.189}{[0.183--0.195]} & \rktwo{16.968}{[16.565--17.362]} & \rkthree{0.592}{[0.586--0.597]} & \rktwo{0.736}{[0.733--0.739]} &  \\
\,CT2Rep & \rknorm{0.371}{[0.368--0.373]} & \rknorm{0.032}{[0.027--0.036]} & \rknorm{0.031}{[0.027--0.034]} & \rkone{0.136}{[0.031--0.144]} & \rknorm{0.366}{[0.356--0.376]} & \rknorm{0.219}{[0.212--0.226]} & \rknorm{27.478}{[26.874--28.089]} & \rknorm{0.558}{[0.553--0.564]} & \rkthree{0.729}{[0.726--0.732]} &  \\
\,M3D-LaMed & \rknorm{0.376}{[0.373--0.378]} & \rknorm{0.029}{[0.026--0.033]} & \rknorm{0.027}{[0.024--0.030]} & \rknorm{0.035}{[0.029--0.040]} & \rkthree{0.457}{[0.445--0.468]} & \rknorm{0.186}{[0.180--0.191]} & \rkthree{16.976}{[16.498--17.469]} & \rkone{0.613}{[0.608--0.618]} & \rkone{0.757}{[0.754--0.760]} &  \\
\,PIRTA & \rkthree{0.376}{[0.374--0.379]} & \rkthree{0.060}{[0.053--0.066]} & \rktwo{0.065}{[0.058--0.073]} & \rknorm{0.062}{[0.053--0.071]} & \rknorm{0.313}{[0.303--0.322]} & \rknorm{0.226}{[0.216--0.237]} & \rknorm{25.011}{[24.436--25.560]} & \rknorm{0.524}{[0.519--0.529]} & \rknorm{0.693}{[0.690--0.696]} &  \\
\,DEAR & \rktwo{0.383}{[0.380--0.386]} & \rktwo{0.062}{[0.052--0.072]} & \rkthree{0.059}{[0.052--0.066]} & \rkthree{0.091}{[0.068--0.118]} & \rknorm{0.444}{[0.429--0.461]} & \rktwo{0.250}{[0.240--0.261]} & \rknorm{19.364}{[18.875--19.847]} & \rknorm{0.580}{[0.575--0.585]} & \rknorm{0.721}{[0.718--0.724]} &  \\
\rowcolor{oursRowBg}\textbf{\,FetalRep} & \rkone{0.391}{[0.388--0.395]} & \rkone{0.129}{[0.112--0.147]} & \rkone{0.144}{[0.127--0.162]} & \rktwo{0.134}{[0.113--0.165]} & \rkone{0.515}{[0.497--0.536]} & \rkone{0.358}{[0.347--0.370]} & \rkone{11.515}{[11.231--11.825]} & \rktwo{0.612}{[0.605--0.619]} & \rknorm{0.697}{[0.694--0.701]} & \cellcolor{white}\multirow{-12.6}{*}{${<}0.001$\;} \\
\midrule
\multicolumn{11}{@{}l}{\rule[-0.75ex]{0pt}{2.65ex}\textbf{\textcolor{panelTag}{\textit{c}}\enspace \textit{External validation ($n = 318$)}}} \\
\midrule
\,Med3DVLM & \rknorm{0.374}{[0.365--0.383]} & \rknorm{0.045}{[0.030--0.063]} & \rknorm{0.028}{[0.019--0.038]} & \rktwo{0.308}{[0.091--0.327]} & \rkone{0.540}{[0.492--0.579]} & \rktwo{0.245}{[0.207--0.278]} & \rknorm{29.661}{[26.857--32.627]} & \rknorm{0.179}{[0.173--0.185]} & \rknorm{0.277}{[0.271--0.284]} &  \\
\,RadFM & \rknorm{0.365}{[0.358--0.373]} & \rknorm{0.013}{[0.005--0.024]} & \rknorm{0.008}{[0.003--0.018]} & \rknorm{0.068}{[0.042--0.094]} & \rkthree{0.481}{[0.435--0.522]} & \rknorm{0.156}{[0.135--0.177]} & \rknorm{13.616}{[12.610--14.613]} & \rkone{0.234}{[0.226--0.243]} & \rkone{0.364}{[0.358--0.371]} &  \\
\,CT2Rep & \rkthree{0.383}{[0.375--0.393]} & \rknorm{0.068}{[0.054--0.085]} & \rknorm{0.053}{[0.043--0.064]} & \rknorm{0.147}{[0.069--0.231]} & \rknorm{0.434}{[0.382--0.481]} & \rknorm{0.194}{[0.170--0.217]} & \rknorm{17.242}{[15.689--18.739]} & \rknorm{0.176}{[0.169--0.184]} & \rknorm{0.319}{[0.313--0.324]} &  \\
\,M3D-LaMed & \rktwo{0.394}{[0.385--0.403]} & \rkthree{0.069}{[0.054--0.087]} & \rkthree{0.054}{[0.043--0.068]} & \rknorm{0.101}{[0.073--0.135]} & \rknorm{0.442}{[0.383--0.495]} & \rknorm{0.188}{[0.165--0.211]} & \rktwo{11.566}{[10.578--12.588]} & \rknorm{0.200}{[0.193--0.208]} & \rkthree{0.338}{[0.332--0.344]} &  \\
\,PIRTA & \rknorm{0.376}{[0.368--0.385]} & \rknorm{0.059}{[0.042--0.075]} & \rknorm{0.040}{[0.028--0.054]} & \rknorm{0.193}{[0.081--0.216]} & \rknorm{0.409}{[0.361--0.453]} & \rknorm{0.210}{[0.178--0.245]} & \rknorm{20.459}{[18.613--22.369]} & \rkthree{0.221}{[0.212--0.230]} & \rktwo{0.354}{[0.348--0.361]} &  \\
\,DEAR & \rknorm{0.383}{[0.374--0.393]} & \rktwo{0.087}{[0.060--0.116]} & \rktwo{0.069}{[0.043--0.105]} & \rkthree{0.206}{[0.120--0.269]} & \rknorm{0.443}{[0.384--0.491]} & \rkthree{0.218}{[0.191--0.246]} & \rkthree{13.418}{[12.217--14.566]} & \rknorm{0.208}{[0.200--0.217]} & \rknorm{0.337}{[0.330--0.344]} &  \\
\rowcolor{oursRowBg}\textbf{\,FetalRep} & \rkone{0.438}{[0.425--0.452]} & \rkone{0.274}{[0.205--0.336]} & \rkone{0.240}{[0.185--0.309]} & \rkone{0.440}{[0.277--0.527]} & \rktwo{0.527}{[0.475--0.572]} & \rkone{0.376}{[0.312--0.444]} & \rkone{7.469}{[6.808--8.167]} & \rktwo{0.223}{[0.215--0.231]} & \rknorm{0.333}{[0.327--0.340]} & \cellcolor{white}\multirow{-12.6}{*}{${<}0.001$\;} \\
\midrule
\multicolumn{11}{@{}l}{\rule[-0.75ex]{0pt}{2.65ex}\textbf{\textcolor{panelTag}{\textit{d}}\enspace \textit{Stage~2 ablation on within-scanner validation ($n = 915$)}}} \\
\midrule
\,Report SFT & \rknorm{0.465}{[0.456--0.474]} & \rknorm{0.173}{[0.131--0.214]} & \rknorm{0.141}{[0.112--0.173]} & \rkthree{0.338}{[0.208--0.447]} & \rktwo{0.669}{[0.614--0.727]} & \rknorm{0.424}{[0.390--0.456]} & \rkone{5.139}{[4.846--5.466]} & \rknorm{0.702}{[0.692--0.711]} & \rktwo{0.807}{[0.801--0.813]} &  \\
\,Structured SFT & \rknorm{0.468}{[0.459--0.478]} & \rkthree{0.194}{[0.158--0.231]} & \rknorm{0.161}{[0.133--0.191]} & \rknorm{0.295}{[0.219--0.384]} & \rkone{0.669}{[0.615--0.728]} & \rknorm{0.462}{[0.426--0.496]} & \rknorm{5.405}{[5.085--5.751]} & \rknorm{0.703}{[0.693--0.713]} & \rkthree{0.807}{[0.801--0.812]} &  \\
\,Report SFT + GRPO & \rkthree{0.478}{[0.469--0.488]} & \rknorm{0.185}{[0.150--0.219]} & \rkthree{0.162}{[0.136--0.192]} & \rktwo{0.344}{[0.200--0.393]} & \rknorm{0.635}{[0.604--0.682]} & \rkthree{0.463}{[0.426--0.496]} & \rktwo{5.178}{[4.874--5.508]} & \rkthree{0.704}{[0.694--0.713]} & \rkone{0.808}{[0.802--0.814]} &  \\
\,Classifier-guided SFT & \rktwo{0.490}{[0.480--0.502]} & \rktwo{0.236}{[0.193--0.280]} & \rktwo{0.207}{[0.174--0.245]} & \rknorm{0.324}{[0.243--0.422]} & \rknorm{0.634}{[0.603--0.678]} & \rktwo{0.531}{[0.497--0.562]} & \rkthree{5.325}{[5.016--5.655]} & \rktwo{0.704}{[0.694--0.714]} & \rknorm{0.801}{[0.795--0.806]} &  \\
\rowcolor{oursRowBg}\textbf{\,FetalRep} & \rkone{0.509}{[0.498--0.521]} & \rkone{0.281}{[0.239--0.319]} & \rkone{0.273}{[0.235--0.311]} & \rkone{0.357}{[0.269--0.440]} & \rkthree{0.662}{[0.604--0.724]} & \rkone{0.572}{[0.533--0.606]} & \rknorm{5.404}{[5.099--5.733]} & \rkone{0.706}{[0.697--0.715]} & \rknorm{0.795}{[0.788--0.801]} & \cellcolor{white}\multirow{-8.8}{*}{${<}0.001$\;} \\
\bottomrule
\end{tabular}%
}
\endgroup
\end{table}%
}

\begin{document}

\title{A Unified Framework for Automated Report Generation from Multi-Sequence Fetal Brain MRI}
\titlerunning{Automated Report Generation from Multi-Sequence Fetal MRI}

\author{Xuguang~Bai\inst{1*} \and Hongjia~Yang\inst{1*} \and
Zhonghan~Wang\inst{1} \and Yijin~Li\inst{1} \and Yi~Liao\inst{2} \and\newline
Yifei~Chen\inst{1} \and Zihan~Li\inst{1} \and Haibo~Qu\inst{2} \and
Mingxuan~Liu\inst{1\dagger} \and Qiyuan~Tian\inst{1\dagger}}
\authorrunning{X. Bai et al.}
\institute{School of Biomedical Engineering, Tsinghua Medicine,\\
Tsinghua University, Beijing, China
\and Department of Radiology, West China Second University Hospital\\
of Sichuan University, Chengdu, China}

\maketitle
\begingroup
  \renewcommand{\thefootnote}{\ensuremath{\ast}}
  \footnotetext{These authors contributed equally to this work.}
  \renewcommand{\thefootnote}{\ensuremath{\dagger}}
  \footnotetext{Corresponding authors
    (\href{mailto:arktisx@foxmail.com}{\nolinkurl{arktisx@foxmail.com}},
    \href{mailto:qiyuantian@tsinghua.edu.cn}{\nolinkurl{qiyuantian@tsinghua.edu.cn}}).}
\endgroup

\begin{abstract}
Fetal magnetic resonance imaging (MRI) complements prenatal ultrasound in assessing fetal brain abnormalities and obstetric conditions.
However, reviewing images across multiple sequences and planes is time-consuming, and radiologists specializing in fetal MRI are scarce.
Automated report generation could reduce radiologists' workload but remains largely unexplored in fetal MRI.
To fill this gap, we propose FetalRep, a unified two-stage framework for multi-sequence fetal brain MRI report generation.
We developed and evaluated FetalRep using 14,356 examinations (96,026 3D volumes) paired with clinical reports from three centers.
In Stage~1, FetalRep trains sequence-specific 3D encoders to align full volumes and brain crops with reports.
Compositional Semantic Matching weights image--report pairs by similarity in abnormalities, placental location, fetal position, and gestational age.
Each encoder also learns to predict latent features of other sequences from the same examination.
In Stage~2, FetalRep conditions report generation on frozen multi-scale features and structured findings predicted by a dedicated classifier.
Reinforcement learning rewards reports that faithfully convey these findings.
Extensive experiments demonstrate that FetalRep achieved the highest clinical report quality score (CRG-final) in within-scanner (0.509 vs.\ 0.405 for DEAR), cross-scanner (0.391 vs.\ 0.383 for DEAR), and external validation (0.438 vs.\ 0.394 for M3D-LaMed).
Together, FetalRep establishes a scalable foundation for automated multi-sequence fetal MRI reporting and advances standardized prenatal neuroimaging assessment across diverse clinical settings.

\end{abstract}

\section{Introduction}

Fetal magnetic resonance imaging (MRI) offers superior soft-tissue contrast and a wide multiplanar field of view, serving as an important complement to prenatal ultrasound in clarifying suspected developmental or structural fetal brain anomalies and obstetric conditions such as placenta previa to guide clinical management~\cite{griffiths2017meridian,saleem2014fetal,prayer2023isuog}. Clinical fetal brain MRI routinely combines four sequences to obtain complementary information and improve diagnostic accuracy~\cite{prayer2023isuog}: T2-weighted turbo spin-echo (TSE) delineates fine anatomical morphology, balanced turbo field-echo (BTFE) highlights vascular and fluid-filled structures, T1-weighted imaging (T1) characterizes tissue composition and developmental maturation, and diffusion-weighted imaging (DWI) identifies hypoxic--ischemic injury. Because of continuous fetal motion, all four sequences are acquired as thick-slice stacks, with TSE and BTFE sampled across axial, coronal, and sagittal planes for comprehensive evaluation of fetal anatomy.

The complexity of fetal brain MRI acquisition complicates clinical interpretation. First, each examination typically comprises 10 to 20 thick-slice stacks. Radiologists must cross-reference sequences and planes to evaluate gestational structures and subtle cerebral anomalies despite motion artifacts and rapidly evolving brain morphology~\cite{gholipour2017normative,ebner2020automated,prayer2023isuog}, making interpretation time-consuming and demanding. Second, fetal radiologists require specialized training beyond general radiology and are consequently scarce, particularly in low-resource regions~\cite{prayer2023isuog}. These challenges highlight the pressing need for automated tools to assist fetal brain MRI interpretation and report generation, yet this task remains largely unexplored for multi-sequence clinical examinations.

Three-dimensional (3D) medical vision--language models (VLMs) and report generators have advanced rapidly~\cite{hamamci2026ctrate,bai2024m3d,xin2025med3dvlm,lee2024pirta,wu2025radfm,hamamci2024ct2rep,shui2025fvlm,li2025medvista3d,blankemeier2026merlin,wang2026medvolr1}. Adapting these methods to fetal MRI, however, presents four domain-specific challenges. First, fetal MRI encompasses differing fields of view: full-uterus scans obscure subtle intracranial abnormalities, whereas brain-only crops discard extra-cerebral gestational structures. Second, binary instance pairing in image--text pretraining separates clinically similar examinations in representation space. Existing label-guided methods~\cite{wang2022medclip,liang2025medfilip,gao2026corlip} target single-aspect or binary labels, whereas fetal MRI requires graded similarity across abnormalities, placental location, fetal position, and gestational age. Third, fetal MRI interpretation integrates multiple sequences that are often incomplete across examinations. Multi-sequence models~\cite{lee2024pirta,wu2025radfm} supervised solely by full reports miss contrast-specific findings when sequences are absent, resulting in degraded performance. Finally, 3D report generators~\cite{hamamci2024ct2rep,zhou2026dear,bai2024m3d,xin2025med3dvlm,lee2024pirta,wu2025radfm} optimized with token-level cross-entropy favor common normal findings over long-tailed abnormalities. Even with disease prompts~\cite{jin2024promptmrg} and reinforcement learning~\cite{shao2024deepseekmath,liu2026scaling}, these models struggle to detect rare findings from incomplete sequences and report them faithfully.

\begin{figure}[t!]
  \centering
  \includegraphics[width=0.95\textwidth]{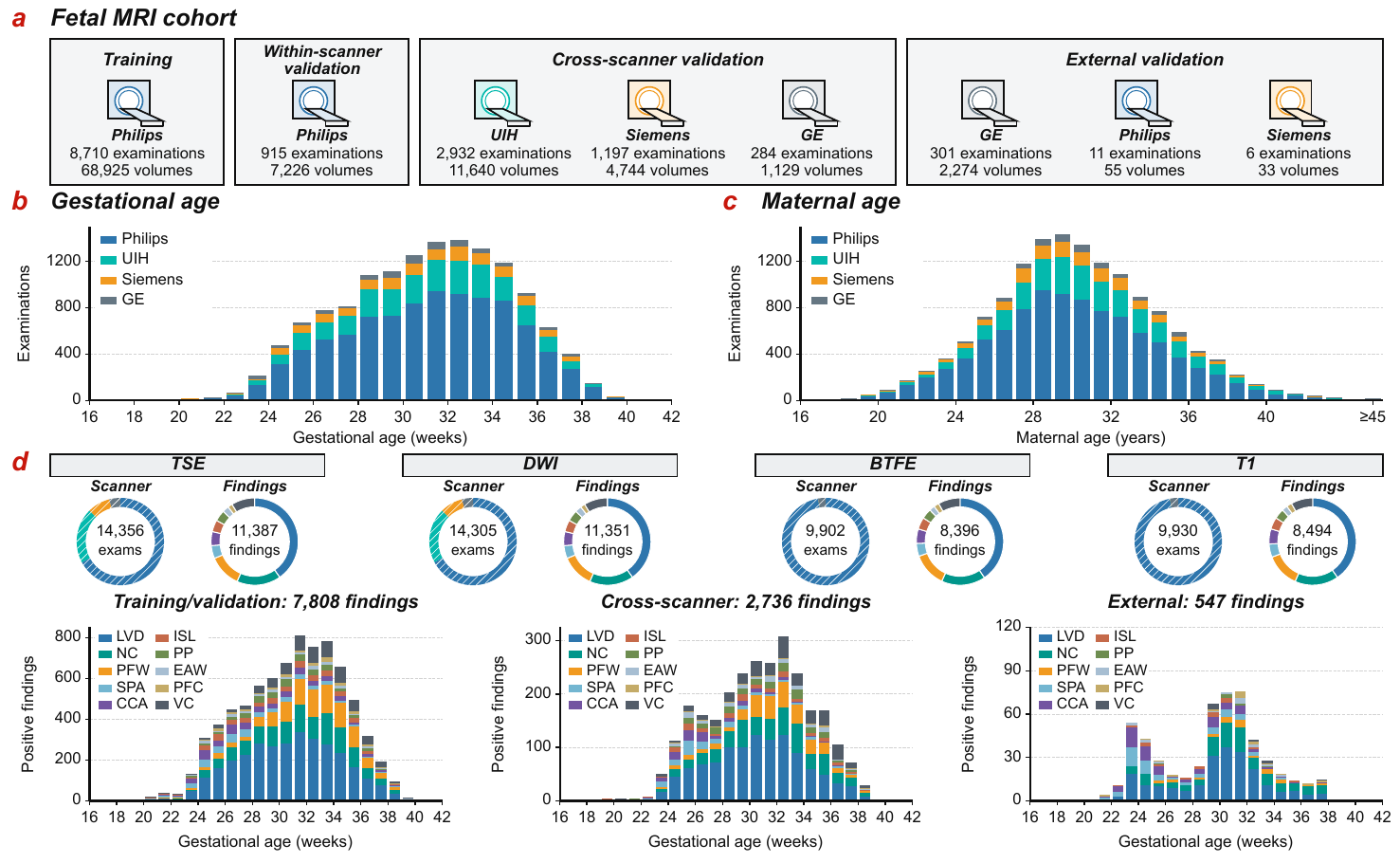}
  \caption{\textbf{Overview of the multi-center fetal MRI dataset.} \textbf{a}, Cohort allocation across training ($n = 8{,}710$) and within-scanner ($n = 915$), cross-scanner ($n = 4{,}413$), and external ($n = 318$) validation cohorts. \textbf{b},\textbf{c}, Gestational (\textbf{b}) and maternal (\textbf{c}) age histograms by vendor. \textbf{d}, Examination (\textit{Scanner}, hatched) and positive-finding (\textit{Findings}, solid) composition by MRI sequence, and positive finding counts across gestational weeks. LVD, lateral ventricular dilation; NC, nuchal cord; PFW, posterior fossa widening; SPA, septum pellucidum abnormality; CCA, corpus callosum abnormality; ISL, intracranial signal lesion; PP, placenta previa; EAW, extra-axial space widening; PFC, posterior fossa cyst; VC, ventricular cyst.}\label{fig:cohort}
\end{figure}

\begin{figure}[t!]
  \centering
  \includegraphics[width=0.95\textwidth]{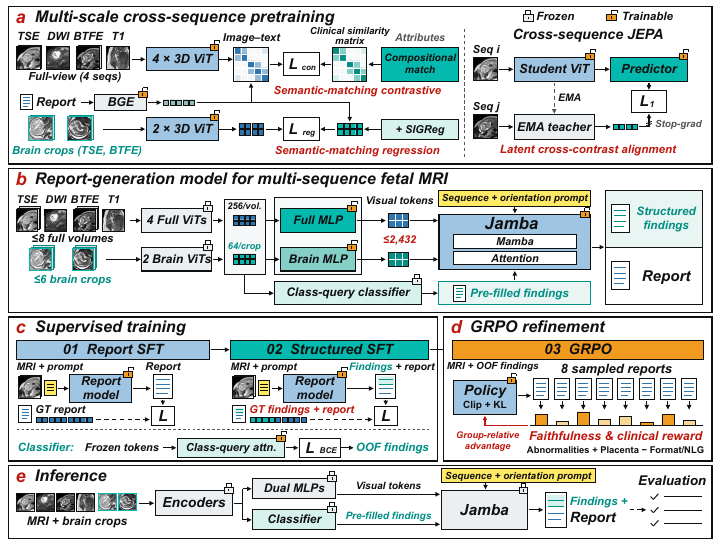}
\caption{\textbf{Overview of the FetalRep framework.}
\textbf{a}, Encoders at different scales are pretrained with
Compositional Semantic Matching-based MRI--report alignment and cross-sequence JEPA, with SIGReg regularizing brain-crop alignment.
\textbf{b}, Frozen visual tokens feed the class-query classifier and
condition Jamba through scale-specific projectors.
\textbf{c}, Report SFT trains full-report generation, and Structured
SFT then introduces a findings prefix. Five-fold classifier training yields
out-of-fold (OOF) prefixes.
\textbf{d}, GRPO rewards report continuations that preserve the findings
in fixed OOF prefixes.
\textbf{e}, At inference, ensemble-predicted findings pre-fill the prefix
and guide report generation.
Closed/open padlocks denote frozen/trainable modules.
EMA, exponential moving average; GT, ground truth;
BCE, binary cross-entropy; NLG, natural language generation.}
\label{fig:method}
\end{figure}

To address these challenges, we propose FetalRep, the first unified framework for multi-sequence fetal brain MRI report generation, developed and evaluated on an unprecedented multi-center dataset of 14,356 examinations (96,026 3D volumes) paired with clinical reports (Fig.~\ref{fig:cohort}). In Stage~1, FetalRep pretrains four sequence-specific full-view and two brain-crop 3D Vision Transformers (ViTs)~\cite{dosovitskiy2021vit} against clinical reports via Compositional Semantic Matching across abnormalities, placental location, fetal position, and gestational age. Concurrently, FetalRep applies a cross-sequence joint-embedding predictive architecture (JEPA)~\cite{assran2023ijepa} so each encoder predicts latent representations of co-acquired sequences without voxel-wise registration (Fig.~\ref{fig:method}a). In Stage~2, FetalRep conditions a Jamba~\cite{lieber2024jamba} generator on frozen multi-scale visual tokens and a structured-findings prefix predicted by a lightweight class-query classifier. During training, FetalRep further optimizes Jamba with Kullback--Leibler (KL)-regularized Group Relative Policy Optimization (GRPO)~\cite{shao2024deepseekmath} to faithfully convey these predicted findings~\cite{hamamci2025crg}. At inference, the classifier pre-fills this prefix to guide report generation (Fig.~\ref{fig:method}b--e). FetalRep outperforms existing 3D VLMs in within-scanner abnormality probing and clinical report quality across internal, cross-scanner, and external cohorts, facilitating large-scale prenatal neuroimaging studies and consistent fetal brain and obstetric assessment in routine clinical practice.

\section{Method}

\subsection{Overview}
FetalRep generates a report $\hat{T}_i$ from a potentially incomplete multi-sequence fetal MRI examination $i$ (paired with $T_i$ in training). Available 3D thick-slice stacks fill $\le 8$ full-view slots $\mathcal{V}_i^{\mathrm{full}}$ (axial, coronal, sagittal TSE and BTFE, T1, DWI), masking absent slots. Each volume (placenta, fetal posture, brain, maternal background) is reoriented slice-first, cubic-spline resampled to $4 \times 1 \times 1\,\mathrm{mm}$, center-cropped or zero-padded to $32 \times 256 \times 256$, and $z$-score normalized (clipped to $[-5, 5]$). In parallel, Fetal-BET~\cite{faghihpirayesh2024fetalbet} predicts 3D brain masks on tri-planar TSE and BTFE ($\le 6$ slots) for patch-aligned $32 \times 128 \times 128$ centroid crops $\mathcal{V}_i^{\mathrm{brain}}$ to form $\mathcal{V}_i = (\mathcal{V}_i^{\mathrm{full}}, \mathcal{V}_i^{\mathrm{brain}})$, masking crops with $<90\%$ mask retention or $<10\%$ sequence-median mask volume in brain pretraining, probing, and classification. In Stage~1 (Fig.~\ref{fig:method}a), six sequence-specific 3D ViTs ($E_{\mathrm{full}}^{(s)}, E_{\mathrm{brain}}^{(s)}$) are pretrained on $(\mathcal{V}_i, T_i)$ via $\mathcal{L}_{\mathrm{full}}, \mathcal{L}_{\mathrm{brain}}$, yielding pooled tokens $\mathcal{H}_i = \{\mathbf{H}_i^{(s)}\}$. In Stage~2 (Fig.~\ref{fig:method}b--d), projectors map frozen tokens to $\mathbf{X}_i^{\mathrm{vis}} = f_{\mathrm{proj}}(\mathcal{H}_i)$, a class-query classifier predicts structured findings $\hat{\mathbf{c}}_i = f_{\mathrm{cls}}(\mathcal{H}_i)$, and Jamba $\pi_\theta$ is trained via two-step SFT on $T_i$ and GRPO ($\mathcal{J}(\theta)$). At inference (Fig.~\ref{fig:method}e), frozen ViTs, $f_{\mathrm{proj}}$, and ensemble $f_{\mathrm{cls}}$ map valid $\mathcal{V}_i$ to $(\mathbf{X}_i^{\mathrm{vis}}, \hat{\mathbf{c}}_i)$, and $\pi_\theta(\cdot \mid \mathbf{X}_i^{\mathrm{vis}}, \hat{\mathbf{c}}_i)$ greedily decodes $\hat{T}_i$.

\subsection{Stage 1: Multi-Scale Cross-Sequence Vision--Language Pretraining}
\noindent\textbf{Dual-Scale Visual and Report Encoding.}
In Stage~1, $i$ indexes a training 3D stack, $s$ indexes the sequence
within a scale, and $T_i$ denotes its report.
We pretrain six 12-layer 3D ViT-Base encoders from scratch: four full-view ($E_{\mathrm{full}}^{(s)}$: TSE, BTFE, T1, DWI) and two brain-crop ($E_{\mathrm{brain}}^{(s)}$: TSE, BTFE). Each visual encoder jointly fine-tunes a paired Chinese text encoder (\texttt{bge-base-zh-v1.5}~\cite{xiao2024bge}) on complete reports (Fig.~\ref{fig:method}a). Each $4 \times 16 \times 16$ patch forms one token.
Cross-sequence prediction uses unpooled penultimate-layer tokens
$\mathbf{U}_i^{(s)}$ ($2{,}048$ full-view, $512$ brain-crop, $d=768$).
Image--report alignment uses their spatial mean $\mathbf{p}_i^{(s)}$
and the report's \texttt{[CLS]} embedding $\mathbf{t}_i$.
After Stage~1, local $2 \times 2 \times 2$ pooling reduces
$\mathbf{U}_i^{(s)}$ to $\mathbf{H}_i^{(s)}$ ($256$/$64$ tokens)
for Stage~2 and probing.

\noindent\textbf{Compositional Semantic Matching.}
Binary instance matching may separate clinically similar patients.
We therefore introduce Compositional Semantic Matching (CSM), which
assigns graded weights to sample pairs $(i,j)$ from report-derived
clinical attributes. Four attribute groups are
extracted from each $T_i$ (Sect.~\ref{sec:setup}): 10 binary abnormality labels
(eight intracranial findings, nuchal cord, and placenta previa), six
nonexclusive placental-site labels (five uterine walls and
placenta previa), fetal position (cephalic, breech, or transverse),
and gestational age $\mathrm{GA}_i$ in days.

For observed groups, $\tilde{S}_{\mathrm{abn}}(i,j)$ and $S_{\mathrm{plac}}(i,j)$
are Jaccard similarities of the positive abnormality sets and reported
placental sites, respectively. We set $\tilde{S}_{\mathrm{abn}}(i,j)=1$ when both
observed abnormality sets are empty, preserving obstetric and gestational
similarity among normal scans. Gestational-age similarity is
$S_{\mathrm{ga}}(i,j)=\exp(-[(\mathrm{GA}_i-\mathrm{GA}_j)/\sigma]^2)$,
with $\sigma=14$ days. Fetal-position similarity $S_{\mathrm{pos}}(i,j)$ is $1$
for matching positions and $0.5$ otherwise. Any attribute group missing from either report receives a neutral factor of $1$. Overall similarity between samples $i$ and $j$ is
\begin{equation}
  W_{ij}^{\mathrm{attr}}
  =
  \tilde{S}_{\mathrm{abn}}(i,j)
  S_{\mathrm{plac}}(i,j)
  S_{\mathrm{ga}}(i,j)
  S_{\mathrm{pos}}(i,j)^{0.5}.
\end{equation}
We set $W_{ij}^{\mathrm{attr}}=0$ if no attribute group is shared by both reports. The matching weight $W_{ij}$ is $1$ within the same examination and $W_{ij}^{\mathrm{attr}}$ otherwise.

\noindent\textbf{Scale-Specific Contrastive and Consensus Regression Objectives.}
We use separate CSM alignment objectives for full-view volumes and brain crops to account for their different anatomical coverage. Full-view volumes capture visual evidence of brain and obstetric findings described in the complete reports. CSM weights serve as soft targets for bidirectional contrastive learning, preserving discrimination across examinations while accounting for clinical similarity. For a batch of
$B$ pairs from sequence $s$, $\mathbf{p}_i^{(s)}$ and $\mathbf{t}_i$ are linearly
projected and $\ell_2$-normalized to $\mathbf{v}_i^{(s)}$ and $\hat{\mathbf{t}}_i$,
respectively. The image--report matching logit is
$a_{ij}=\mathbf{v}_i^{(s)\top}\hat{\mathbf{t}}_j/\tau$ with learnable
temperature $\tau$ initialized at $0.07$. The row- and column-normalized targets are
$P_{ij}^{\mathrm{v}\to\mathrm{t}}=W_{ij}/\sum_{k=1}^{B}W_{ik}$
and $P_{ij}^{\mathrm{t}\to\mathrm{v}}=W_{ji}/\sum_{k=1}^{B}W_{ki}$,
respectively. The symmetric cross-entropy is
\begin{equation}
  \mathcal{L}_{\mathrm{con}}^{(s)}
  = -\frac{1}{2B}\sum_{i=1}^{B}\sum_{j=1}^{B}
  \left[
    P_{ij}^{\mathrm{v}\to\mathrm{t}}
    \log\frac{\exp(a_{ij})}{\sum_{k=1}^{B}\exp(a_{ik})}
    +
    P_{ij}^{\mathrm{t}\to\mathrm{v}}
    \log\frac{\exp(a_{ji})}{\sum_{k=1}^{B}\exp(a_{ki})}
  \right].
\end{equation}

Brain crops focus on the fetal brain region, so contrastive alignment with full reports can push apart representations of cases with similar brain findings when the reports differ in obstetric details. Following LeVLJEPA~\cite{kuhn2026levljepa}, we adopt bidirectional negative-free prediction with CSM-weighted consensus targets. For valid brain-crop samples $i\in\mathcal{B}_s$ from
$s\in\{\mathrm{TSE},\mathrm{BTFE}\}$, we project $\mathbf{p}_i^{(s)}$ and
$\mathbf{t}_i$ to $d$-dimensional embeddings $\mathbf{z}_i^{\mathrm{v}}$
and $\mathbf{z}_i^{\mathrm{t}}$. Two cross-modal MLPs predict each modality's
consensus target from the other: $h_{\mathrm{v}}(\mathbf{z}_i^{\mathrm{v}})$
predicts $\tilde{\mathbf{z}}_i^{\mathrm{t}}$ and
$h_{\mathrm{t}}(\mathbf{z}_i^{\mathrm{t}})$ predicts
$\tilde{\mathbf{z}}_i^{\mathrm{v}}$. For modality $u\in\{\mathrm{v},\mathrm{t}\}$, the consensus target is
$\tilde{\mathbf{z}}_i^u =
\mathrm{sg}\bigl((1-\alpha)\mathbf{z}_i^u
+ \alpha\sum_{m=1}^{|\mathcal{B}_s|+M}\tilde{P}_{im}\mathbf{z}_m^u\bigr)$,
where $\alpha=0.5$ and $\mathrm{sg}$ denotes stop-gradient. The weights
$\tilde{P}_{im} = W_{im} / \sum_{r=1}^{|\mathcal{B}_s|+M} W_{ir}$
are normalized over the current batch and a detached first-in-first-out
(FIFO) queue of $M=1{,}024$ image--report tuples. Both directions
minimize the mean squared prediction error
\begin{equation}
  \mathcal{L}_{\mathrm{reg}}^{(s)}
  = \frac{1}{2|\mathcal{B}_s|d}
  \sum_{i\in\mathcal{B}_s}
  \left(
    \left\lVert h_{\mathrm{v}}(\mathbf{z}_i^{\mathrm{v}})
       - \tilde{\mathbf{z}}_i^{\mathrm{t}}\right\rVert_2^2
    +
    \left\lVert h_{\mathrm{t}}(\mathbf{z}_i^{\mathrm{t}})
       - \tilde{\mathbf{z}}_i^{\mathrm{v}}\right\rVert_2^2
  \right).
\end{equation}
To prevent representation collapse without negative pairs, we apply Sketched Isotropic Gaussian
Regularization (SIGReg)~\cite{balestriero2025lejepa} separately to the visual
and report embeddings. With weight $\lambda_{\mathrm{reg}}=0.02$, the brain-crop alignment loss is
\begin{equation}
\mathcal{L}_{\mathrm{align}}^{(s)}
= (1-2\lambda_{\mathrm{reg}})\mathcal{L}_{\mathrm{reg}}^{(s)}
+ \lambda_{\mathrm{reg}}\bigl(\mathcal{L}_{\mathrm{SIGReg}}^{\mathrm{v},(s)}
+ \mathcal{L}_{\mathrm{SIGReg}}^{\mathrm{t},(s)}\bigr).
\end{equation}

\noindent\textbf{Gradient-Calibrated Cross-Sequence JEPA.}
To complement report alignment with cross-contrast anatomical learning,
we apply cross-sequence JEPA~\cite{assran2023ijepa} across co-acquired
sequences (Fig.~\ref{fig:method}a).
The full-view branch uses 12 directed sequence pairs (anchoring each tuple to a TSE plane $d_i$ paired with same-plane BTFE and single-stack DWI and T1), and the brain-crop
branch predicts in both directions between valid TSE and BTFE crops. For source
sequence $s$ and target $s'$, the query-attention predictor $g_{s\to s'}$ pools
online tokens $\mathbf{U}_i^{(s)}$ conditioned on
orientation embedding $\mathbf{e}_{d_{i,s\to s'}}$ ($d_i$, or a neutral index between DWI and T1) to predict the mean token
$\overline{\mathbf{u}}_i^{(s')}$ of the exponential-moving-average (EMA, $0.996 \to 1.0$) target encoder for co-acquired sequence $s'$,
avoiding voxel-wise registration.
Over batch pairs $\mathcal{B}_{s,s'}$ with both sequences valid and active targets $\mathcal{S}_s = \{s' \neq s : |\mathcal{B}_{s,s'}| > 0\}$, parameter-free layer normalization
$\mathrm{LN}$ yields
\begin{equation}
  \mathcal{L}_{\mathrm{JEPA}}^{(s)}
  = \frac{1}{|\mathcal{S}_s|}\!
    \sum_{s'\in\mathcal{S}_s}\!
    \frac{1}{|\mathcal{B}_{s,s'}|d}\!
    \sum_{i\in\mathcal{B}_{s,s'}}\!
    \bigl\lVert
      \mathrm{LN}\bigl(
        g_{s\to s'}(\mathbf{U}_i^{(s)},\mathbf{e}_{d_{i,s\to s'}})
      \bigr)
      -
      \mathrm{sg}\bigl(
        \mathrm{LN}(\overline{\mathbf{u}}_i^{(s')})
      \bigr)
    \bigr\rVert_1.
\end{equation}

Matching visual-encoder gradient norms ($\sim$30\% JEPA gradient share) sets target weights $\lambda_{\mathrm{full}}=15$
and $\lambda_{\mathrm{brain}}=1.0$ (linearly warmed up), giving branch losses
\begin{equation}
\mathcal{L}_{\mathrm{full}} =
\sum_s \bigl(\mathcal{L}_{\mathrm{con}}^{(s)}
+ \lambda_{\mathrm{full}}\mathcal{L}_{\mathrm{JEPA}}^{(s)}\bigr),
\mathcal{L}_{\mathrm{brain}} =
\sum_s \mathcal{L}_{\mathrm{align}}^{(s)}
+ (\lambda_{\mathrm{brain}}/2)\sum_s \mathcal{L}_{\mathrm{JEPA}}^{(s)},
\end{equation}
where the brain-crop JEPA loss is averaged over both $\mathrm{TSE}\leftrightarrow\mathrm{BTFE}$ directions.

\subsection{Stage 2: Structured-Finding-Guided Report Generation}
\noindent\textbf{Multimodal Architecture and Progressive Supervised Fine-Tuning.}
The six pretrained ViTs remain frozen. Two scale-specific two-layer GELU MLP
projectors ($f_{\mathrm{proj}}$) map the pooled tokens $\mathbf{H}_i^{(s)}$
into visual tokens $\mathbf{X}_i^{\mathrm{vis}}$ ($\le 2{,}432$ tokens in total),
which are interleaved with sequence--orientation tags and fed to Jamba~\cite{lieber2024jamba} ($\sim$9.3B parameters, Fig.~\ref{fig:method}b). To accommodate missing sequences, training retains all available sequences
with probability 40\%, only TSE and DWI with probability 50\%, or TSE while
independently dropping BTFE, T1, and DWI at 15\% in the remaining 10\%. Step~01 (\textit{Report SFT}) fine-tunes the projectors and Jamba on
image--report pairs to learn the structure and clinical phrasing of complete reports.
Step~02 (\textit{Structured SFT}) trains the model to emit standardized
findings before the report, establishing an explicit diagnostic prefix that can
be pre-filled (Fig.~\ref{fig:method}c). At inference, the model uses all available
sequences and deterministic greedy decoding.

\noindent\textbf{Class-Query Classifier Pre-Filling for Diagnostic Guidance.}
Unweighted token-level cross-entropy in Step~02 provides limited
supervision for rare findings, so we use a class-query classifier $f_{\mathrm{cls}}$
to predict the findings prefix. The classifier uses 15 queries covering the 10
abnormalities and five uterine wall sites, sharing the placenta previa query
across abnormality and six-site placental prediction. Five-fold
training uses valid frozen tokens $\mathbf{H}_i^{(s)}$, the same modality dropout (plus $10\%$ token dropout),
and positive-weighted binary cross-entropy ($w_c^{+} = N_{\mathrm{neg},c}/\max(N_{\mathrm{pos},c}, 1)$). Decision thresholds are
selected per sequence-availability setting (full, TSE+DWI-only, or partial)
using the F1 scores of out-of-fold (OOF) predictions (Fig.~\ref{fig:method}b--c).
At inference, predictions from the five-fold ensemble pre-fill the Step~02
interface without retraining Jamba (\textit{Classifier-guided SFT}, Fig.~\ref{fig:method}e).
To avoid in-sample leakage, each examination's RL prefix $\hat{\mathbf{c}}_i$ is predicted from the round's retained sequences by the held-out fold classifier (Fig.~\ref{fig:method}c--d).

\noindent\textbf{Faithfulness Reinforcement Learning via KL-Regularized GRPO.}
Even with a pre-filled prefix, token-level likelihood training can still omit
rare positive findings during continuation. Step~03 therefore optimizes
report-level clinical faithfulness via KL-regularized
GRPO~\cite{shao2024deepseekmath} (Fig.~\ref{fig:method}d) over four rounds of $160$ non-overlapping examinations stratified to $75\%$ abnormality-positive and $25\%$ all-negative cases.
Given retained visual tokens $\mathbf{X}_i^{\mathrm{vis}}$ and modality-matched OOF prefix $\hat{\mathbf{c}}_i$,
we sample $G=8$ continuations
$y_g \sim \pi_{\theta_{\mathrm{old}}}(\cdot \mid
\mathbf{X}_i^{\mathrm{vis}},\hat{\mathbf{c}}_i)$ ($g=1,\ldots,G$),
parse each with Claude-Sonnet-4.6, and filter out invalid parses or groups with $G_i < 2$ valid continuations or zero reward spread. Retained continuations are scored against $\hat{\mathbf{c}}_i$ via
\begin{equation}
R(y_g)=s_1(y_g)+s_2(y_g)+R_{\mathrm{fmt}}(y_g)+R_{\mathrm{nlg}}(y_g),
\end{equation}
combining linear Clinically Relevant Generation (CRG) scores $s_m(y_g) = w_m(\mathrm{TP}_m - \mathrm{FN}_m) - \mathrm{FP}_m$~\cite{hamamci2025crg} for 10 abnormalities ($s_1$) and six
placental sites ($s_2$, using fixed training-pool weights $w_m$; Sect.~\ref{sec:setup}) with non-positive header/length/repetition ($R_{\mathrm{fmt}}$) and ROUGE-L ($R_{\mathrm{nlg}}$) penalties. The initial advantage
$A_g^{(0)}=(R(y_g)-\bar{R}_i)/\sigma_{\mathrm{round}}$, normalized by group mean $\bar{R}_i$ and round root-mean-square centered reward $\sigma_{\mathrm{round}}$~\cite{liu2025drgrpo}, is clipped,
recentered, importance-reweighted from the $75\%/25\%$ round split to training-pool prevalence, and
rescaled to $\hat{A}_g$ ($|\hat{A}_g|\leq 6$). Training maximizes
\begin{equation}
  \label{eq:stage2_grpo}
  \mathcal{J}(\theta)
  = \mathbb{E}\Bigl[
    \tfrac{1}{G_i}\textstyle\sum_{g=1}^{G_i}
    \tfrac{1}{|\mathcal{K}_g|}\sum_{t\in\mathcal{K}_g}
    \bigl(
      \min(\rho_{g,t}\hat{A}_g,\,\tilde{\rho}_{g,t}\hat{A}_g)
      - \beta\,\mathbb{D}_{\mathrm{KL}}
        (\pi_{\theta,t}\parallel\pi_{\mathrm{ref},t})
    \bigr)
  \Bigr].
\end{equation}
Given the same visual tokens, prefix, and preceding tokens $y_{g,<t}$,
$\pi_{\theta,t}$, $\pi_{\theta_{\mathrm{old}},t}$, and
$\pi_{\mathrm{ref},t}$ denote the next-token distributions of the current,
old sampling, and frozen Step~02 reference policies ($\beta=0.02$). The ratio
$\rho_{g,t}=\pi_{\theta,t}(y_{g,t})/\pi_{\theta_{\mathrm{old}},t}(y_{g,t})$
is clipped to $[0.80,1.28]$ to obtain $\tilde{\rho}_{g,t}$, and the minimum term in Eq.~\eqref{eq:stage2_grpo} is lower-bounded at $3\hat{A}_g$ when $\hat{A}_g < 0$. Meanwhile, $\mathcal{K}_g$ retains tokens with $|\log \rho_{g,t}| < 1$ to stabilize Mixture-of-Experts routing. Scoring continuations against fixed
$\hat{\mathbf{c}}_i$ rewards faithful reporting of predicted findings rather than label memorization.

\section{Experiments}

\subsection{Datasets and Experimental Setup}\label{sec:setup}
\noindent\textbf{Multi-Center Cohorts and Clinical Labels.}
With IRB approval and waived informed consent, the cohort comprised 14,356 fetal MRI examinations (96,026 3D volumes) with Chinese reports (Fig.~\ref{fig:cohort}a). The 1.5T Philips scans from Center~A were split into 8,710 training and 915 within-scanner validation examinations. Cross-scanner validation at Center~A included 4,413 examinations acquired on UIH 1.5T, Siemens 3.0T, and GE 3.0T scanners, while external validation included 318 examinations from Centers~B and~C on GE, Philips, and Siemens scanners, with no patient overlap. DeepSeek-V3.2~\cite{deepseekai2025deepseekv32} parsed training reports and Claude-Sonnet-4.6 parsed all evaluation reports (reference and generated). GA in days was $7 \times \text{weeks} + \text{days}$.
A blinded radiologist reviewed 500 stratified reference reports (200 training and 300 evaluation, 100 per cohort). Cell-level agreement was 98.6\% across 8,500 clinical attributes. Abnormality macro-F1 was 0.923 (micro-F1, 0.950), placental macro-F1 was 0.924, and fetal position accuracy was 98.6\%.

\noindent\textbf{Evaluation Metrics and Baselines.} We evaluated two stages: \textit{(1) Frozen-encoder probing.} We used 8,696 training scans (14 lacked structured labels) for 5-fold cross-validation and 915 for within-scanner validation. Class-query probes (OOF standardized-logit gating) predicted 10 abnormalities (macro-AUROC, macro-AP). Linear/ridge probes predicted placental location (macro-AUROC), fetal position (balanced accuracy), and GA (MAE). FetalRep-TSE, M3D-CLIP~\cite{bai2024m3d}, and Med3DVLM-SigLIP~\cite{xin2025med3dvlm} used identical TSE inputs. \textit{(2) Report generation.} We compared generated and reference reports across all cohorts. The primary metric, CRG-final, averaged section-level CRG~\cite{hamamci2025crg} for 10 abnormalities and 6 placental sites. For $T$ pooled slots, $\mathrm{CRG}=s_{\max}/(2s_{\max}-s)$, where $A=\mathrm{TP}+\mathrm{FN}$, $w=(T-A)/(2A)$, $s_{\max}=wA$, and $s=w(\mathrm{TP}-\mathrm{FN})-\mathrm{FP}$. We also measured abnormality macro-F1/recall/precision, position and placental macro-F1, GA MAE, BLEU-4~\cite{papineni2002bleu}, and ROUGE-L~\cite{lin2004rouge}. Baselines: CT2Rep~\cite{hamamci2024ct2rep}, DEAR~\cite{zhou2026dear}, M3D-LaMed~\cite{bai2024m3d}, and Med3DVLM~\cite{xin2025med3dvlm} (axial TSE, coronal/sagittal fallback), zero-padded 4-channel axial PIRTA~\cite{lee2024pirta}, and multi-volume RadFM~\cite{wu2025radfm}, using eligible scans from the same training cohort.

\begin{figure}[t!]
  \centering
  \includegraphics[width=0.95\textwidth]{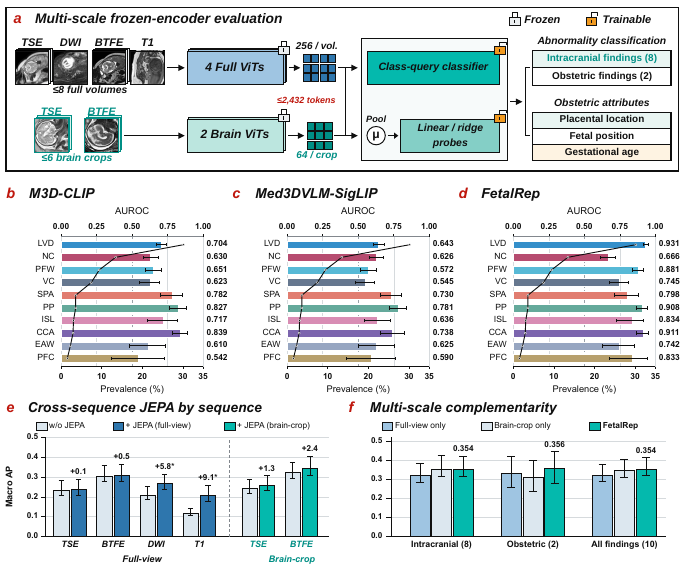}
  \caption{\textbf{Evaluation of frozen pretrained encoders on the within-scanner validation cohort ($n = 915$).} \textbf{a}, Multi-scale probing setup with frozen 3D ViTs and trainable class-query and linear/ridge probes. \textbf{b}--\textbf{d}, Per-finding AUROC (bars; 95\% CIs) and prevalence (lines) for M3D-CLIP (\textbf{b}), Med3DVLM-SigLIP (\textbf{c}), and FetalRep (\textbf{d}; abbreviations in Fig.~\ref{fig:cohort}d). \textbf{e}, Single-sequence macro-AP gains (percentage points) from cross-sequence JEPA ($^*P < 0.05$). \textbf{f}, Multi-scale macro-AP across intracranial (8), obstetric (2), and all (10) findings.}\label{fig:stage1}
\end{figure}

\noindent\textbf{Implementation Details.} We trained on four 80\,GB A800 GPUs. Stage~1 used AdamW (30 epochs, batch size 32) with learning rates (vision, text, predictor) of $(10^{-4},2\times10^{-5},10^{-4})$ for full views and $(2.5\times10^{-5},2.5\times10^{-5},10^{-4})$ for brain crops. Stage~2 comprised the five-fold classifier (12 epochs, lr~$10^{-3}$, batch size 64), Report SFT (4 epochs, lr~$10^{-5}$, batch size 16), Structured SFT (2 epochs, lr~$5\times10^{-6}$), and GRPO (4 rounds of 160 scans, lr~$10^{-6}$). Two-sided tests used 2,000 paired bootstraps (probing and all 95\% CIs) and 10,000 Holm-adjusted permutations (report generation).

% =========================================================================
% Table 1: Stage-1 Frozen-Encoder Benchmark & Multi-Sequence Ablation (LNCS)
% =========================================================================
\definecolor{oursbg}{HTML}{E3F5F1}
\definecolor{rankone}{HTML}{8B1E1E}
\definecolor{ranktwo}{HTML}{173F7A}

\newcommand{\normcell}[2]{\makecell[c]{#1\\[-1.8pt]{\scriptsize\textcolor{black!72}{[#2]}}}}
\newcommand{\bestcell}[2]{\makecell[c]{\textcolor{rankone}{\textbf{#1}}\\[-1.8pt]{\textcolor{rankone}{\scriptsize[#2]}}}}
\newcommand{\secondcell}[2]{\makecell[c]{\textcolor{ranktwo}{\textbf{#1}}\\[-1.8pt]{\textcolor{ranktwo}{\scriptsize[#2]}}}}
\newcommand{\sigmark}{\rlap{\kern0.04em\raisebox{0.34em}[0pt][0pt]{\small$\ast$}}}
\newcommand{\wocsm}{(w/o CSM)}

\begin{table}[t!]
  \caption{\textbf{Frozen-encoder probing results in within-scanner validation ($n = 915$).} Five-fold cross-validation used 8,696 training scans. Brackets: 95\% bootstrap CIs. \mbox{$^*P < 0.05$} (two-sided, unadjusted) vs.\ the shaded rows: FetalRep-TSE (benchmark, identical TSE inputs) or FetalRep (ablation, all available sequences per scale). \textcolor{rankone}{\textbf{Red}} and \textcolor{ranktwo}{\textbf{blue}} mark first and second per block.}\label{tab:stage1_ablation}
  \centering
  \renewcommand{\arraystretch}{0.82}
  \setlength{\tabcolsep}{3.4pt}
  \resizebox{\textwidth}{!}{%
  \begin{tabular}{lccccccc}
    \toprule
    \multirowcell{2.4}[0pt][l]{\textbf{Method}} & \multicolumn{4}{c}{\textbf{Abnormality classification}} & \multicolumn{3}{c}{\textbf{Obstetric attribute probes}} \\
    \cmidrule(lr){2-5} \cmidrule(lr){6-8}
     & \makecell[c]{All findings\\Macro AUROC $\uparrow$} & \makecell[c]{All findings\\Macro AP $\uparrow$} & \makecell[c]{Intracranial (8)\\Macro AP $\uparrow$} & \makecell[c]{Obstetric (2)\\Macro AP $\uparrow$} & \makecell[c]{Placental loc.\\Macro AUROC $\uparrow$} & \makecell[c]{Fetal position\\Bal.\ acc. $\uparrow$} & \makecell[c]{Gestational age\\MAE (days) $\downarrow$} \\
    \midrule
    \multicolumn{8}{l}{\textit{Single-sequence TSE benchmark}} \\
    \midrule
    M3D-CLIP & \secondcell{0.693\sigmark}{0.659--0.725} & \secondcell{0.160\sigmark}{0.144--0.208} & \secondcell{0.155\sigmark}{0.134--0.210} & \secondcell{0.180\sigmark}{0.147--0.241} & \normcell{0.684\sigmark}{0.662--0.704} & \normcell{0.632\sigmark}{0.596--0.675} & \normcell{9.372\sigmark}{8.865--9.895} \\
    Med3DVLM-SigLIP & \normcell{0.648\sigmark}{0.616--0.681} & \normcell{0.119\sigmark}{0.110--0.146} & \normcell{0.110\sigmark}{0.101--0.138} & \normcell{0.153\sigmark}{0.125--0.210} & \bestcell{0.758}{0.740--0.776} & \bestcell{0.746}{0.687--0.813} & \secondcell{9.092\sigmark}{8.619--9.573} \\
    \rowcolor{oursbg} \textbf{FetalRep-TSE} & \bestcell{0.771}{0.742--0.800} & \bestcell{0.272}{0.244--0.327} & \bestcell{0.269}{0.236--0.330} & \bestcell{0.284}{0.211--0.375} & \bestcell{0.758}{0.738--0.778} & \secondcell{0.704}{0.657--0.761} & \bestcell{5.562}{5.223--5.898} \\
    \midrule
    \multicolumn{8}{l}{\textit{Multi-sequence ablation study}} \\
    \midrule
    Full-view only \wocsm & \normcell{0.771\sigmark}{0.741--0.799} & \normcell{0.280\sigmark}{0.252--0.331} & \normcell{0.265\sigmark}{0.234--0.321} & \normcell{0.337}{0.255--0.426} & \normcell{0.798\sigmark}{0.782--0.815} & \normcell{0.727}{0.667--0.793} & \normcell{5.415\sigmark}{5.108--5.738} \\
    Full-view only (w/o JEPA) & \normcell{0.799\sigmark}{0.769--0.829} & \normcell{0.325\sigmark}{0.296--0.377} & \normcell{0.322\sigmark}{0.289--0.378} & \normcell{0.336}{0.260--0.426} & \normcell{0.817}{0.800--0.834} & \normcell{0.699}{0.649--0.758} & \normcell{5.033}{4.758--5.317} \\
    Full-view only & \normcell{0.796\sigmark}{0.766--0.825} & \normcell{0.323\sigmark}{0.290--0.378} & \normcell{0.321\sigmark}{0.284--0.383} & \normcell{0.333\sigmark}{0.257--0.419} & \normcell{0.817}{0.800--0.834} & \bestcell{0.749}{0.691--0.812} & \normcell{5.130\sigmark}{4.847--5.448} \\
    \cmidrule(lr){1-8}
    Brain-crop only \wocsm & \normcell{0.805\sigmark}{0.777--0.833} & \normcell{0.310\sigmark}{0.277--0.366} & \normcell{0.313\sigmark}{0.276--0.377} & \normcell{0.296\sigmark}{0.225--0.385} & \normcell{0.788\sigmark}{0.769--0.805} & \normcell{0.711}{0.656--0.777} & \normcell{5.335\sigmark}{5.032--5.631} \\
    Brain-crop only (w/o JEPA) & \normcell{0.804\sigmark}{0.777--0.831} & \normcell{0.313\sigmark}{0.285--0.365} & \normcell{0.325\sigmark}{0.291--0.384} & \normcell{0.264\sigmark}{0.198--0.352} & \normcell{0.777\sigmark}{0.759--0.795} & \normcell{0.678}{0.641--0.728} & \normcell{6.003\sigmark}{5.666--6.333} \\
    Brain-crop only & \bestcell{0.825}{0.800--0.850} & \secondcell{0.346}{0.310--0.403} & \bestcell{0.355}{0.315--0.423} & \normcell{0.309}{0.235--0.401} & \normcell{0.780\sigmark}{0.763--0.797} & \normcell{0.689\sigmark}{0.644--0.740} & \normcell{5.157\sigmark}{4.867--5.447} \\
    \cmidrule(lr){1-8}
    FetalRep \wocsm & \normcell{0.809\sigmark}{0.780--0.836} & \normcell{0.329\sigmark}{0.297--0.385} & \normcell{0.316\sigmark}{0.279--0.380} & \bestcell{0.379}{0.299--0.472} & \normcell{0.809\sigmark}{0.793--0.826} & \normcell{0.736}{0.676--0.798} & \normcell{5.036}{4.746--5.333} \\
    FetalRep (w/o JEPA) & \normcell{0.811\sigmark}{0.781--0.839} & \normcell{0.344}{0.312--0.397} & \normcell{0.341}{0.306--0.400} & \secondcell{0.356}{0.277--0.445} & \secondcell{0.820}{0.804--0.837} & \normcell{0.736}{0.678--0.801} & \secondcell{4.944}{4.669--5.231} \\
    \rowcolor{oursbg} \textbf{FetalRep} & \bestcell{0.825}{0.799--0.851} & \bestcell{0.354}{0.321--0.413} & \secondcell{0.354}{0.315--0.421} & \secondcell{0.356}{0.279--0.444} & \bestcell{0.821}{0.805--0.837} & \secondcell{0.737}{0.681--0.802} & \bestcell{4.901}{4.628--5.203} \\
    \bottomrule
  \end{tabular}%
  }
\end{table}

\subsection{Multi-Sequence Representation Evaluation}
On identical TSE inputs in the within-scanner cohort ($n = 915$), \textbf{FetalRep-TSE} exceeded M3D-CLIP and Med3DVLM-SigLIP in macro-AUROC (0.771 vs.\ 0.693 and 0.648) and macro-AP (0.272 vs.\ 0.160 and 0.119) across 10 abnormalities (all $P<0.001$). GA MAE was lower (5.562 vs.\ 9.372 and 9.092 days, both $P<0.001$), while placental macro-AUROC matched that of Med3DVLM-SigLIP (0.758, Table~\ref{tab:stage1_ablation}).

With all available sequences at each scale, \textit{Brain-crop only} achieved higher macro-AP than \textit{Full-view only} for the eight intracranial findings (0.355 vs.\ 0.321, Fig.~\ref{fig:stage1}f). \textit{Full-view only} yielded higher macro-AP for the two obstetric findings (0.333 vs.\ 0.309), placental macro-AUROC and fetal-position balanced accuracy. With all six encoders, \textbf{FetalRep} achieved an overall macro-AUROC of 0.825, macro-AP of 0.354, placental macro-AUROC of 0.821 and GA MAE of 4.901 days (Table~\ref{tab:stage1_ablation}, Fig.~\ref{fig:stage1}b--d).

\noindent\textbf{Stage 1 Pretraining Ablations.}
Replacing CSM with binary pairing reduced macro-AP across the 10
abnormalities in \textit{Full-view only} (0.323 to 0.280, $P=0.003$),
\textit{Brain-crop only} (0.346 to 0.310, $P=0.001$), and
\textbf{FetalRep} (0.354 to 0.329, $P=0.015$). Abnormality macro-AUROC
declined in all three configurations, as did placental macro-AUROC
in \textit{Full-view only} and \textbf{FetalRep}
($P\leq0.020$, Table~\ref{tab:stage1_ablation}).
Cross-sequence JEPA increased macro-AP across all six encoders
(Fig.~\ref{fig:stage1}e), gaining 1.3 and 2.4 percentage points (pp) for
brain-crop TSE and BTFE, 0.1 and 0.5~pp for full-view TSE and BTFE,
and 5.8 and 9.1~pp for full-view DWI and T1 (both $P<0.05$).
With JEPA, \textit{Brain-crop only} improved in macro-AP (0.313 to 0.346)
and GA MAE (6.003 to 5.157 days), and \textbf{FetalRep} improved in
macro-AUROC (0.811 to 0.825) and macro-AP (0.344 to 0.354).
In \textit{Full-view only}, macro-AP remained similar (0.325 to 0.323)
and fetal-position balanced accuracy increased from 0.699 to 0.749
(Table~\ref{tab:stage1_ablation}).

\tabReportSota

\subsection{Multi-Cohort Report Generation}
FetalRep had the highest CRG-final (all $P<0.001$ vs.\ the next-best baseline), highest placental macro-F1, and lowest GA MAE in each cohort (Table~\ref{tab:fetalrep_sota}a--c). In within-scanner validation ($n=915$), FetalRep outperformed DEAR on CRG-final (0.509 [95\% CI, 0.498--0.521] vs.\ 0.405) and abnormality macro-F1 (0.281 [95\% CI, 0.239--0.319] vs.\ 0.085). Five of six baselines repeated normal templates, with high BLEU-4 (0.643--0.672) and ROUGE-L (0.770--0.786) but low abnormality macro-F1 (0.031--0.085).

In cross-scanner validation ($n=4{,}413$), FetalRep surpassed DEAR on CRG-final (0.391 [95\% CI, 0.388--0.395] vs.\ 0.383) and abnormality macro-F1 (0.129 [95\% CI, 0.112--0.147] vs.\ 0.062). FetalRep led on position macro-F1 (0.515 vs.\ 0.474 for RadFM and 0.313 for PIRTA). M3D-LaMed had the highest ROUGE-L (0.757 vs.\ 0.697 for FetalRep) but scored only 0.029 on abnormality macro-F1.

\begin{figure}[!t]
  \centering
  \includegraphics[width=0.95\textwidth]{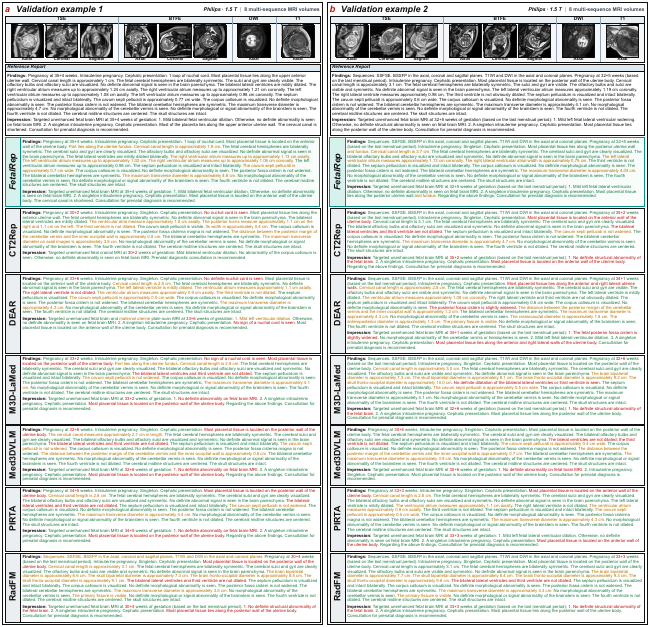}
  \caption{\textbf{Qualitative comparison of generated fetal MRI reports.} \textbf{a},\textbf{b}, Generated reports from FetalRep and six 3D baselines vs.\ reference reports (black) with representative 1.5T MRI slices for two validation cases (translated from Chinese). Green, reference agreement; yellow, partial agreement, biometric offsets, or unconfirmed details; red, missed or contradicted findings.}\label{fig:qualitative}
\end{figure}

At external Centers~B and~C ($n=318$), FetalRep's CRG-final was 0.438 (95\% CI, 0.425--0.452) vs.\ 0.394 for M3D-LaMed and abnormality macro-F1 was 0.274 (95\% CI, 0.205--0.336) vs.\ 0.087 for DEAR. All models had less lexical overlap as phrasing varied. RadFM led on BLEU-4 and ROUGE-L but had only 0.013 abnormality macro-F1.

\noindent\textbf{Stage 2 Report Generation Ablations.}
Within-scanner CRG-final and abnormality macro-F1 (Table~\ref{tab:fetalrep_sota}d) improved modestly over \textit{Report SFT} (0.465, 0.173) with full-report GRPO (\textit{Report SFT + GRPO}, 0.478, 0.185) or Jamba-generated prefixes (\textit{Structured SFT}, 0.468, 0.194). Pre-filling findings with the class-query classifier (\textit{Classifier-guided SFT}) raised these scores to 0.490 and 0.236, although free-text continuation omitted some predicted positives relative to the standalone classifier (0.518, 0.340). GRPO training with fixed OOF prefixes (\textbf{FetalRep}) increased macro-recall from 0.207 to 0.273 and macro-F1 to 0.281. CRG-final reached 0.509 ($P<0.001$ vs.\ both \textit{Classifier-guided SFT} and \textit{Report SFT}), and FetalRep surpassed the standalone classifier in cross-scanner CRG-final (0.391 vs.\ 0.380, $P<0.001$).

\noindent\textbf{Qualitative Comparison and Error Analysis.}
Qualitatively (Fig.~\ref{fig:qualitative}), FetalRep captured coexisting bilateral mild ventriculomegaly, nuchal cord, anterior placenta, and cervical shortening (Fig.~\ref{fig:qualitative}a) and unilateral left ventriculomegaly with posterior placenta (Fig.~\ref{fig:qualitative}b), whereas baselines output normal templates, missed unilateral or cord findings, mislocalized the placenta, or fabricated biometry. Remaining errors involved borderline T1 or cavum septi pellucidi false positives under motion and external biometric offsets.

\section{Discussion and Conclusion}

FetalRep, the first vision--language framework for multi-sequence fetal MRI reporting, learned complementary intracranial and obstetric features via scale-specific CSM and cross-sequence JEPA, strengthening DWI and T1 encoders. Class-query pre-filling separated detection from report continuation, which we refined with KL-regularized GRPO. FetalRep led in CRG-final across within-scanner, cross-scanner, and external cohorts.

Several limitations remain. First, alignment, rewards, and evaluation rely on LLM-parsed labels, where noise or biometric offsets may persist despite reviewing 500 cases. Second, our scope covers only fetal brain MRI and ten abnormalities, motivating expansion to broader cerebral pathologies and fetal body regions. Third, this retrospective design requires prospective multi-center studies to evaluate clinical applicability. Overall, FetalRep aims to assist radiologists in multi-sequence prenatal MRI reporting.

\begin{credits}
\subsubsection{\ackname}
This work was supported by the National Natural Science Foundation of China (grant numbers 82572198, 82672619), the Natural Science Foundation of Sichuan Province (grant number 2025ZNSFSC1768), the Scientific Research Project of Sichuan Medical Association (grant number 2024HR130), the Science and Technology Department of Sichuan Province, China (grant number 25SYSX0255), the Tsinghua University Startup Fund, and the Tsinghua University Dushi Program (grant numbers 20241080026, 20251080056, 20261080018).

\subsubsection{\discintname}
The authors have no competing interests to declare that are relevant to the content of this article.
\end{credits}

\bibliographystyle{splncs04}
\bibliography{references}

\end{document}